\PassOptionsToPackage{hyphens}{url}
\documentclass[11pt, a4paper]{article}

\usepackage[a4paper, margin=2.5cm]{geometry}
\usepackage{iftex}
\ifPDFTeX
  \usepackage[T1]{fontenc}
  \usepackage[utf8]{inputenc}
  \usepackage[english]{babel}
\else
  \usepackage{fontspec}
  \usepackage[english, bidi=basic, provide=*]{babel}
  \babelprovide[import, onchar=ids fonts]{english}
  \babelfont{rm}{Noto Sans}
\fi

\usepackage{amsmath}
\usepackage{booktabs}
\usepackage{array}
\usepackage{graphicx}
\usepackage[numbers,sort&compress]{natbib}
\usepackage{hyperref}
\hypersetup{hidelinks}

\graphicspath{{figures/}}
\newcommand{\yhat}{\hat{y}}

\newcommand{\maybeincludegraphics}[2][]{%
  \IfFileExists{figures/#2.pdf}{\includegraphics[#1]{#2}}{%
  \IfFileExists{figures/#2.png}{\includegraphics[#1]{#2}}{%
  \IfFileExists{figures/#2.jpg}{\includegraphics[#1]{#2}}{%
  \IfFileExists{figures/#2.jpeg}{\includegraphics[#1]{#2}}{%
  \IfFileExists{figures/#2.eps}{\includegraphics[#1]{#2}}{%
  \IfFileExists{#2.pdf}{\includegraphics[#1]{#2}}{%
  \IfFileExists{#2.png}{\includegraphics[#1]{#2}}{%
  \IfFileExists{#2.jpg}{\includegraphics[#1]{#2}}{%
  \IfFileExists{#2.jpeg}{\includegraphics[#1]{#2}}{%
  \IfFileExists{#2.eps}{\includegraphics[#1]{#2}}{%
    \framebox{\parbox[c][2.5cm][c]{0.8\linewidth}{\centering\small Figure placeholder (file not found): \texttt{\detokenize{#2}}}}%
  }}}}}}}}}}%
}

\title{One prediction, many explanations: evolutionary multi-objective evidence search over discourse units for suicide-risk detection}

\author{
  V\'ictor Ramos-Osuna\thanks{Corresponding author. E-mail: \texttt{victor.ramos.osuna@upm.es}. ORCID: 0009-0009-6139-967X} \and
  Ra\'ul Lara-Cabrera\thanks{E-mail: \texttt{raul.lara@upm.es}. ORCID: 0000-0002-7959-1936} \and
  Alberto D\'iaz-\'Alvarez\thanks{E-mail: \texttt{alberto.diaz@upm.es}. ORCID: 0000-0002-4150-9052} \\[0.8em]
  \small E.T.S.I. Sistemas Inform\'aticos, Universidad Polit\'ecnica de Madrid \\
  \small Calle Alan Turing s/n, 28031 Madrid, Spain
}

\date{}

\begin{document}

\maketitle

\begin{abstract}
Detectors of suicide risk in social-media posts must justify their output with evidence that reflects what the model uses. Most explanation methods return a single fixed-size explanation and are rarely compared at equal cost with search-based alternatives. We formulate evidence extraction for an ordinal four-level risk detector as tri-objective search over elementary discourse units (EDUs), minimizing insufficiency, incomprehensiveness and size, and solve it with multi-objective evolutionary algorithms. Units are removed through the attention mask, and counterfactual training limits out-of-distribution effects. Because posts are short (median eight EDUs), the exact Pareto front serves as ground truth for 83\% of them. On 150 held-out Reddit posts, the non-dominated sorting genetic algorithm II (NSGA-II) and the sparse multi-objective evolutionary algorithm SparseEA obtained the highest hypervolume. Where enumeration fits the budget, NSGA-II recovered the exact front. Beyond it, NSGA-II outperformed local interpretable model-agnostic explanations (LIME) and parallel local search (PLS) by 0.03--0.07, a gap that PLS closed only on the longest posts with eight times the budget. With counterfactual training, 65\% of the posts with an exact front admitted at least two near-disjoint minimal sufficient explanations (47\% without), and explanations closer to expert annotations remained sufficient but less comprehensive. On 100 long reviews from the Movies task of the ERASER (Evaluating Rationales And Simple English Reasoning) benchmark, SparseEA outperformed both NSGA-II and LIME. Pareto fronts over discourse units thus offer faithful, inspectable evidence for suicide-risk detectors, although their clinical value remains untested.
\end{abstract}

\noindent\textbf{Keywords:} explainable artificial intelligence; evolutionary computation; multi-objective optimization; faithfulness; rhetorical structure theory; suicide risk; feature selection.

\section{Introduction}

Language models that flag suicide risk in social-media posts are increasingly proposed as aids for moderators and clinicians~\cite{ibrahimov2026xai,malgaroli2023nlp,ji2022mentalbert}. A risk level alone offers little support for decisions, because the people who act on it also need the evidence behind it, in a form they can read and verify. Recent shared tasks therefore ask systems to extract the evidence that supports a suicide-risk level~\cite{chim2024clpsych,varadarajan2024archetypes}, and explanation layers for suicide-risk detectors have been evaluated with crisis counselors~\cite{munz2026dualmode}.

Two requirements pull in different directions. First, the evidence must be \emph{faithful} and reflect what the detector relies on, not what a human expects~\cite{jacovi2021aligning,lyu2024faithful}. Faithfulness is usually measured by intervention, by keeping or removing the selected text and observing the prediction (sufficiency and comprehensiveness~\cite{deyoung2020eraser}). Second, the evidence must be \emph{usable}: short, readable and attached to a clear prediction. Popular attribution methods such as local interpretable model-agnostic explanations (LIME)~\cite{ribeiro2016lime} return a ranking of tokens and leave the explanation size to the user. Search-based methods such as parallel local search optimize faithfulness directly, but for one size and one criterion at a time~\cite{hase2021ood}. Removing tokens also produces inputs the model never saw in training, which can make faithfulness scores reflect distribution shift rather than reliance~\cite{hase2021ood,hooker2019roar}.

We argue that evidence extraction is naturally multi-objective. Keeping fewer units makes an explanation easier to read but less likely to preserve the prediction, and the units whose removal changes the prediction most need not be the ones that preserve it on their own. Instead of one explanation, a detector can be explained by the \emph{Pareto front} of evidence sets that trade off sufficiency, comprehensiveness and size. A recent roadmap for evolutionary computation in explainable AI names the multi-objective optimization of explanations, faithful yet simple, and the generation of diverse explanation sets among its open opportunities~\cite{zhou2025roadmap}. Multi-objective feature attribution has been proposed for tabular models~\cite{wang2024mofae,wang2024gecco}, and evolutionary search has been used to explain text classifiers~\cite{du2021lur,singh2026evodropx}. However, to the best of our knowledge, neither line of work has been compared at equal cost with search-based baselines, nor evaluated against the true optimum.

This paper makes four contributions:
\begin{enumerate}
\item \textbf{A tri-objective formulation of faithful evidence extraction for an ordinal detector.} Sufficiency and comprehensiveness are redefined over risk levels rather than class probabilities, and size is a third objective, so a single run returns explanations of several sizes (Section~\ref{sec:problem}).
\item \textbf{Elementary discourse units (EDUs) as explanation units.} EDUs are clause-like units from rhetorical structure theory (RST)~\cite{mann1988rst}, a middle ground between words and sentences. A single word loses its context, and a sentence can mix relevant and irrelevant content, whereas an EDU is the minimal unit of discourse, usually a clause~\cite{carlson2001rstdt} that expresses a single proposition~\cite{prevot2025segmentation}. Clauses are also few enough per post that the exact front can be enumerated for most posts. Algorithms can then be compared against the true optimum rather than only against each other (Section~\ref{sec:edus}).
\item \textbf{A budget-matched comparison with out-of-distribution control.} Queries are counted per evaluated mask, cache hits included. Baselines include parallel local search (PLS), the strongest search method of Hase et al.~\cite{hase2021ood}, at equal and at its original budget, together with LIME, random search, greedy sufficient input subsets (SIS)~\cite{carter2019sis} and beam search. Deletion uses the attention mask, and the detector receives counterfactual training~\cite{hase2021ood}. Robustness is checked with deletion operations the optimizer never saw (Sections~\ref{sec:method}--\ref{sec:design}). The comparison also yields a simple enumerate-or-evolve rule that matches the hypervolume (HV) of the non-dominated sorting genetic algorithm II (NSGA-II) with 28\% fewer queries (Section~\ref{sec:discussion}).
\item \textbf{An analysis of evidence structure.} We quantify the multiplicity of minimal sufficient sets, joint-only evidence, the cost of plausibility, and the effect of counterfactual training when the unit is a clause (Section~\ref{sec:results}). Because the clinical data cannot be shared, we repeat the comparison on a public benchmark with human rationales, which allows the method to be reproduced and shows that SparseEA can outperform NSGA-II on long documents (Section~\ref{sec:movies}).
\end{enumerate}

The remainder of this paper is organized as follows. Section~\ref{sec:related} reviews related work, and Section~\ref{sec:problem} formulates the problem. Sections~\ref{sec:method} and~\ref{sec:design} describe the method and the experimental design. Section~\ref{sec:results} presents the results, Section~\ref{sec:discussion} discusses their implications and limitations, and Section~\ref{sec:conclusion} concludes the paper.

\section{Related work}\label{sec:related}

\paragraph{Faithfulness and its evaluation} Faithfulness is distinct from plausibility, the agreement with human rationales~\cite{jacovi2021aligning,lyu2024faithful}. ERASER~\cite{deyoung2020eraser} defines sufficiency and comprehensiveness in probability, and token-level F1 and intersection-over-union (IoU) F1 for plausibility. Removing features shifts inputs out of distribution~\cite{hooker2019roar}, removal-based scores can be inflated without changing the behavior they are meant to reveal~\cite{hsia2024goodhart}, and evaluating an attribution with the criterion it was built to optimize risks circular conclusions~\cite{ju2022logic}. Hase et al.~\cite{hase2021ood} showed that this out-of-distribution (OOD) problem affects explanation scores. They proposed counterfactual training (CT), in which models also see randomly masked copies of their inputs, and found that CT matters more than the choice of replacement function, among which the attention mask is a reliable option. Retraining on masked inputs~\cite{madsen2022recursive} and masked fine-tuning that makes masking in-distribution~\cite{madsen2024fmm} pursue the same goal. Sufficiency and comprehensiveness can also serve as training losses, for example to regularize an encoder that extracts rationales for explainable hate speech detection~\cite{mitra2026hate}. We instead use them as search objectives to explain a trained detector as it is. Hase et al. also showed that a parallel local search over fixed-size explanations outperforms LIME, gradient methods and random search. We adopt their CT recipe, with sparsity sampled over discourse units instead of tokens, and their PLS as the main baseline.

\paragraph{Search and evolutionary explanations} Sufficient input subsets~\cite{carter2019sis} remove features greedily while the prediction is kept. Anchors~\cite{ribeiro2018anchors} and genetic algorithms for local rules~\cite{du2021lur} search for rule-like explanations. Multi-objective counterfactual explanations~\cite{dandl2020moc} optimize several criteria with NSGA-II. MOFAE~\cite{wang2024mofae} optimizes faithfulness, sensitivity and complexity of tabular feature attributions with NSGA-III and evaluates fronts with hypervolume. MOGAE~\cite{nematzadeh2025mogae} uses NSGA-II with adaptive mutation to select image superpixels as local explanations and compares them with LIME. EVIDENCE~\cite{dentamaro2025evidence} generates a population of variants built from chunks of an audio spectrogram, keeps those the classifier scores best against the true label, and returns a single filtered signal. The concurrent MOXIE~\cite{chowdhury2026moxie} uses NSGA-II to return a Pareto front of image-segment subsets that trade off prediction preservation and size. For text, Brinner and Zarrie{\ss}~\cite{brinner2023mask} optimize input masks for sufficiency, comprehensiveness and compactness with gradients. EvoDropX~\cite{singh2026evodropx} evolves token-corruption orders to maximize a corruption-curve criterion. Selecting units to explain a prediction is also a form of wrapper feature selection, for which evolutionary multi-objective methods are well established~\cite{xue2016survey}, and SparseEA was designed for sparse problems of this kind~\cite{tian2020sparseea}. These explanation methods differ from ours in three respects: they search over tokens, features or superpixels, they rarely compare against search baselines at equal budget, and they lack access to the true optimum.

\paragraph{Explanation units} Attribution in natural language processing is moving from words to larger units. Word-level saliency is distorted by neighboring words~\cite{jacovi2023neighboring}. CafGa supports user-defined segments~\cite{boyle2025cafga}, MExGen attributes at several levels~\cite{monteiropaes2025mexgen}, and nested attributions link high- and low-level features~\cite{yoshikawa2025nested}. Discourse units have been used inside self-explaining models: Saha et al.~\cite{saha2024stance} aggregate EDU-level stance over RST trees, and Yuan et al.~\cite{yuan2025cdcl} train an attention-based EDU explanation module against human annotations. Concurrently, SPS-LIME~\cite{wu2026spslime} perturbs multi-sentence segments defined by legal rhetorical roles and reports sufficiency and comprehensiveness. No previous work that we know of searches for faithful explanations over RST EDUs of a black-box classifier or exploits the reduced unit count to obtain the exact front.

\paragraph{Multiplicity of explanations} The Rashomon effect describes many models that fit the data equally well but rely on different features~\cite{breiman2001two,fisher2019all}, and explanations of such models can disagree substantially~\cite{muller2023rashomon}. Different attribution methods applied to the same model and input also disagree, and practitioners lack principled ways to resolve it~\cite{krishna2024disagreement}. Counterfactual explanation methods return several diverse counterfactuals per input because a single one may not be actionable~\cite{mothilal2020dice}. Minimal sufficient sets are related to abductive explanations in formal explainable AI, which hold whatever the rest of the input is, and which can be computed with guarantees of minimality for models with a logical encoding~\cite{ignatiev2019abduction}, and SIS can collect several disjoint sufficient subsets~\cite{carter2019sis}. We measure this multiplicity for a black-box transformer at the clause level, where one model and one prediction may admit several near-disjoint minimal sufficient sets. If such sets are common, disagreement between explanation methods need not mean that one of them is wrong, since each may have found a different valid set.

\paragraph{Suicide-risk evidence} Evidence extraction for suicide risk has been studied in shared tasks~\cite{chim2024clpsych} and with theory-driven extraction~\cite{varadarajan2024archetypes}. A dual-mode framework highlights the chat utterances most responsible for a prediction and maps them to risk categories~\cite{munz2026dualmode}. These approaches are not evaluated for faithfulness by removal with control of OOD effects.

\section{Problem formulation}\label{sec:problem}

Let a post $x$ be segmented into $n$ units $u_1,\dots,u_n$ and let a detector $M$ predict an ordinal level $\yhat = M(x)\in\{0,1,2,3\}$ (indicator, ideation, behavior, attempt). An explanation is a non-empty mask $z\in\{0,1\}^n$, where $x_z$ keeps only the selected units and $x_{\bar z}$ removes them. Let $\ell(\cdot)$ be the predicted level and $p(\cdot)$ the probability of $\yhat$. We explain the model as it is, so the objectives refer to $\yhat$ and not to the gold label. Only posts with $\yhat\geq 1$ are explained, because with $\yhat=0$ every subset preserves the level. All objectives lie in $[0,1]$ and are minimized:
\begin{align}
f_1(z) &= \frac{\max\bigl(0,\yhat-\ell(x_z)\bigr)+\lambda\,\bigl(1-p(x_z)\bigr)}{\yhat+\lambda},\label{eq:f1}\\
f_2(z) &= \frac{1-\operatorname{clip}\bigl(\yhat-\ell(x_{\bar z}),0,1\bigr)+\lambda\,p(x_{\bar z})}{1+\lambda},\label{eq:f2}\\
f_3(z) &= \frac{|z|}{n}.\label{eq:f3}
\end{align}
The first objective, $f_1$ (insufficiency), penalizes each level lost when only $z$ is kept. The second, $f_2$ (incomprehensiveness), is low when removing $z$ lowers the level. ERASER defines sufficiency and comprehensiveness as drops in the probability of the predicted class~\cite{deyoung2020eraser}, and SIS treats sufficiency as keeping the decision above a threshold~\cite{carter2019sis}. Necessity and sufficiency have also been formalized as properties of local explanations~\cite{watson2022necessity}, and the correlational counterfactual test measures the shift in the predicted distribution instead of a binary label change~\cite{siegel2024probabilities}. For text classifiers, necessity and sufficiency have been defined as two separate scores per token~\cite{balkir2022necessity}, and factual and counterfactual criteria have been optimized jointly for graph explanations~\cite{tan2022cf2}. We search over subsets of units instead and keep the trade-off between the two criteria as a front. We know of no previous definition for ordinal levels, and ours scores the change in level and uses the probability only to break ties.

The two objectives are deliberately asymmetric. For sufficiency, keeping evidence that supports a lower level is a partial failure, and as a modeling choice the penalty grows with the number of levels lost, which is why $f_1$ is graded. For comprehensiveness, in contrast, removing $z$ either takes the prediction below $\yhat$ or it does not. Once the level drops, the evidence was necessary, and a deeper drop says more about what remains than about $z$. $f_2$ therefore measures whether $z$ is necessary for the predicted level, which is narrower than comprehensiveness as a drop in probability~\cite{deyoung2020eraser}. The probability terms, weighted by $\lambda=0.1$, break ties between masks at the same level. Since $\lambda(1-p)<1$, they never outweigh a level change, so sufficiency and necessity do not depend on $\lambda$. Section~S3 of the supplementary material tests whether the results do. A mask is \emph{sufficient} if and only if $f_1\leq\lambda/(\yhat+\lambda)$ and \emph{necessary} if and only if $f_2\leq\lambda/(1+\lambda)$. In a diagnostic mode used only for analysis, a fourth objective $f_4=1-\mathrm{F1}$ measures word-level disagreement with expert evidence spans. ERASER sufficiency and comprehensiveness in probability~\cite{deyoung2020eraser} are reported separately.

\section{Method}\label{sec:method}

\subsection{Discourse units}\label{sec:edus}
\begin{figure}[tbp]
\centering
\maybeincludegraphics[width=\textwidth]{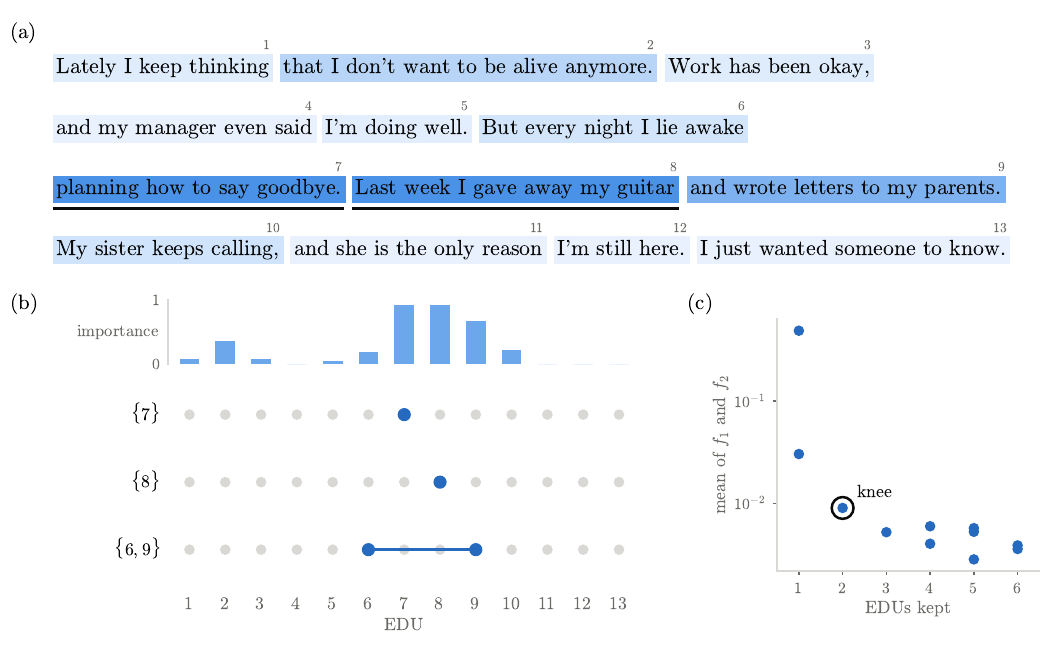}
\caption{The invented case-study post, written by the authors (CT detector, seed 0; predicted level: behavior). (a) The 13 EDUs, numbered and shaded by importance, the frequency with which each appears on the front averaged over explanation sizes; the two underlined EDUs form the knee. (b) Importance of each EDU (bars) and the three minimal sufficient sets (rows; filled dots mark the EDUs in each set). Each set preserves the prediction on its own, and no two share a unit. (c) The Pareto front, shown as the number of EDUs kept against the mean of $f_1$ and $f_2$ (log scale), with the knee. Importance, minimal sets and the knee are defined in Section~\ref{sec:knee}.}\label{fig:edus}
\end{figure}

Posts are segmented into EDUs with the isanlp RST parser v3~\cite{chistova2024rst} (\texttt{gumrrg} model). This model is trained on GUM~\cite{zeldes2017gum}, a multi-genre corpus whose current release includes Reddit discussions, together with a parallel Russian corpus. Only the leaves of the RST tree are used as units, which cover the post without gaps, and EDUs shorter than three words are merged with a neighbor. In a pilot on training posts, EDUs covered 72.1\% of the expert evidence spans (intersection over union, IoU, $\geq 0.5$) with a median of eight units, a better trade-off than sentences or fixed word windows. A unified multilingual parser yielded nearly identical boundaries (boundary F1 0.99) but failed on 4.3\% of posts. Fig.~\ref{fig:edus} shows the segmentation of an invented post.

\subsection{Deletion and counterfactual training}\label{sec:deletion}
A unit is removed by setting the attention mask of its tokens to zero, while positions are unchanged and special tokens are always kept. We verified that randomizing the identities of masked tokens leaves the output bit-identical. Following Hase et al.~\cite{hase2021ood}, the detector receives counterfactual training, in which every mini-batch is doubled with copies that keep a random fraction $s\in\{0.05,0.1,0.2,0.5\}$ of the units under the same deletion operation and label. Hase et al. sample this fraction over tokens, whereas over units $s\leq0.1$ keeps a single clause of a typical post, so half of the CT copies keep one clause with the full label.

\subsection{Evaluation budget}
An evaluator wraps the post, its units, the detector and the deletion operation. Each query evaluates one mask through two forward passes ($x_z$ and $x_{\bar z}$). The budget $B=1000$ counts queries, including those answered from a shared cache, so all methods are compared at equal query cost, regardless of computation time. The result of a run is the non-dominated set of its whole archive.

Because exhaustive enumeration costs $2^n-1$ queries, it fits the budget whenever $n\leq\lfloor\log_2(B+1)\rfloor = 9$. With $B=1000$, enumeration covers 62\% of post--detector pairs, compared with 48\% at $B=250$ and 73\% at $B=4000$, so most posts can be checked against the exact front while search is still needed for the rest. On large posts NSGA-II reached 95\% of its final HV after a median of 500 queries (Section~S1 of the supplementary material). We analyze three regimes: \emph{enumerable} posts ($n\leq 9$), where enumeration makes search unnecessary; \emph{exact-reference} posts ($10\leq n\leq 16$), where enumeration exceeds $B$ but the exact front is still available for evaluation; and \emph{large} posts ($n\geq 17$).

\subsection{Algorithms}
\begin{itemize}
\item \textbf{NSGA-II}~\cite{deb2002nsga2}: binary encoding, population 50, uniform crossover, bit-flip mutation with rate $1/n$, sparse initialization (each mask keeps $k\sim\mathcal{U}\{1,\lceil 0.3n\rceil\}$ units), repair of empty masks and duplicate elimination. The budget is the only stopping rule.
\item \textbf{SparseEA}~\cite{tian2020sparseea}, binary variant aligned with the reference implementation in PlatEMO~\cite{tian2017platemo}. Unit scores are the non-dominated ranks of the $n$ single-unit masks (charged to the budget). Initialization and variation flip one unit at a time by tournament on these scores. Environmental selection is NSGA-II-style without duplicate objective vectors.
\item \textbf{NSGA-III}~\cite{deb2014nsga3} with 56 Das--Dennis reference directions, for the four-objective diagnostic mode only.
\item \textbf{PLS}~\cite{hase2021ood}: ten parallel hill climbers over exactly $k$-sparse masks. Moves are random walks of Hamming-2 swaps to an unseen mask, only improvements are accepted, and the set of visited masks is shared. A climber that finds no unseen neighbor restarts from a random mask of the same size. PLS runs for each (objective, size) pair, with objective $f_1$ or $f_2$ and size $k\in K=\{\min(n-1,\max(1,\mathrm{round}(fn))) : f\in\{0.05,0.1,0.2,0.5\}\}$, and the archives are merged. It is compared (a) at budget $B$, split equally among the pairs, and (b) at $B\cdot|K|\cdot 2$, the original allocation of $B$ per size and objective, denoted PLS$^{\ast}$.
\item \textbf{LIME}~\cite{ribeiro2016lime}, reimplemented over unit masks with the package defaults (cosine kernel of width 25, ridge regression and automatic feature selection). The top-$k$ masks for all $k$ enter the archive.
\item \textbf{Random search} over sparse masks, drawn in batches of 50 with the sampler of the NSGA-II initialization until the budget is spent. A control variant draws the size uniformly from all sizes (Section~\ref{sec:rq1}).
\item \textbf{SIS}~\cite{carter2019sis}: full backward selection, the smallest sufficient state on the path, and collection of disjoint SIS. \textbf{Beam search} applies backward selection with width 5.
\item \textbf{Exhaustive} enumeration of the $2^n-1$ masks when $n\leq 16$, which gives the exact front.
\item Two additional baselines were run only on the 55 posts with $n\geq10$, because shorter posts can be enumerated within the budget, and only for CT detector seed 0 with 10 seeds. \textbf{SMS-EMOA}~\cite{beume2007sms} is a second evolutionary family with the same sampling, variation and repair as NSGA-II but survival by least hypervolume contribution (one offspring per generation). \textbf{Size-bounded enumeration} evaluates every mask that keeps one unit, then every mask that removes one unit, then two, and so on until the budget is spent. Both are reported separately because they cover fewer posts, detectors and seeds than the main methods.
\end{itemize}
NSGA-III and MOEA/D are not among the main baselines. NSGA-III was designed for problems with four or more objectives, where Pareto dominance loses selection pressure, and is used here only in the four-objective diagnostic mode; with three objectives, NSGA-II is the standard dominance-based choice. SparseEA and SMS-EMOA add a sparsity-aware and an indicator-based family, and a decomposition-based family such as MOEA/D was not evaluated.

\subsection{Knee and front summaries}\label{sec:knee}
The knee is selected as in KnEA~\cite{zhang2015knea}. Distances are measured to the hyperplane through the extreme solutions, and points are visited greedily by decreasing distance, each suppressing a neighborhood of relative size $r_g=0.1$, as in MOFAE~\cite{wang2024mofae}. The reported knee is the first point visited, except that fronts with fewer than three points report their most faithful point (lowest mean of $f_1$ and $f_2$). Unit importance is the frequency of each unit on the front, averaged over explanation sizes to remove the bias toward large masks. Minimal sufficient sets are taken from all evaluated subsets and not only from the front, because the front drops dominated sets.

\section{Experimental design}\label{sec:design}

\paragraph{Data} We use the dataset of the Explainable Suicide Risk Detection challenge of the 2026 IEEE Big Data Cup~\cite{bigdatacup2026}, provided by the challenge organizers and originating from The Hong Kong Polytechnic University. It contains Reddit posts from the r/SuicideWatch community, labeled with four ordinal risk levels that follow the taxonomy of Li et al.~\cite{li2025protective,li2022benchmark}: \emph{indicator}, no explicit mention of suicide; \emph{ideation}, explicit suicidal expressions without a plan; \emph{behavior}, explicit suicidal expressions together with self-harm or a suicide plan; and \emph{attempt}, explicit mention of a recent or past attempt. The organizers report that trained annotators assigned the levels following protocols grounded in the Columbia Suicide Severity Rating Scale. A level describes what one post expresses, not the clinical state of its author. Posts also carry expert evidence quotes, which were aligned to character spans by normalized exact matching, with fuzzy matching for quotes of at least four words. The training split has 1,635 posts from 153 authors. The organizers provided the labeled held-out split after the challenge had ended, under its data use agreement. It kept 475 posts from 48 authors after removing training leaks and duplicates, and from these we selected 150 posts from 46 authors with evidence spans and at least two units, round-robin by author and stratified by level and number of spans. No author appears in both splits. The same posts are used for every detector.

\paragraph{Detectors} We fine-tuned MentalRoBERTa-large, the large release of MentalRoBERTa~\cite{ji2022mentalbert}, as a four-class classifier with cross-entropy loss, for three epochs with an effective batch size of 16 and a maximum length of 512 tokens. The order of the levels is used only by the objectives (Section~\ref{sec:problem}). Only 0.6\% of held-out posts are longer and are truncated, and their units beyond the limit cannot affect the prediction. In five-fold author-level cross-validation on the training split it reached a macro-F1 of $0.723\pm0.035$ (folds 0.679--0.765) without CT and $0.704\pm0.030$ (folds 0.654--0.732) with CT. The main detectors are three CT models (seeds 0--2), and three standard models without CT (seeds 0--2) are the sensitivity condition; seeds 1 and 2 were added to check the evidence structure and are analyzed on posts with $n\leq16$. Posts predicted as level 0 are excluded per detector, leaving 144--147 posts.

\paragraph{Protocol} Each post and detector receives 30 runs of NSGA-II, SparseEA, PLS, PLS$^{\ast}$, LIME and random search, one run of SIS, beam and exhaustive enumeration ($n\leq 16$, 83\% of posts), and 10 diagnostic NSGA-III runs. In total, the experiments issued about $1.8\times10^{8}$ budgeted queries but only $3.1\times10^{7}$ forward passes because of caching (91\% hit rate), which amounted to about 121~h of search time on a shared NVIDIA L40S.

\paragraph{Public benchmark} To allow the method to be reproduced, we repeat the comparison on ERASER Movies~\cite{deyoung2020eraser}: movie reviews~\cite{pang2004sentimental} labeled positive or negative, with human rationales~\cite{zaidan2007rationales}. We explain 100 test reviews drawn at random, and each review is its own unit of analysis. With the same EDU segmentation, reviews have a median of 82 units (range 31--212), so every review lies in the large regime. Because the labels are nominal, we apply the formulation of Section~\ref{sec:problem} to a binary level that indicates whether the predicted class is kept. An explanation is sufficient if it preserves the predicted class and necessary if removing it changes the class, and no prediction is excluded.

Because most reviews exceed 512 tokens (median 857, maximum 2,478), the detector is ModernBERT-large~\cite{warner2025modernbert} with a maximum length of 3,072 tokens, which avoids truncation. It is trained on the training split only, with the same CT recipe and hyperparameters as above and three seeds, and reaches a test macro-F1 of 0.990, 0.980 and 0.980. Following ERASER, units are removed by deleting their text, in the CT copies as well. On the fine-tuned detector, deletion and attention masking agreed on the predicted class for 96\% of random masks (median $|\Delta p|=0.006$), so this choice mainly affects comparability with published ERASER results. The search uses the same methods and budget with five optimizer seeds, without PLS$^{\ast}$ or enumeration.

\paragraph{Metrics} We report:
\begin{itemize}
\item hypervolume (HV), the volume of objective space that a front dominates up to a reference point, which grows when its points improve and when they cover more of the trade-off. For each post, all runs, including the exhaustive one, are pooled, and their non-dominated set forms a pseudo-front, the best front known for that post. Objectives are normalized by 1.1 times its nadir point, the worst value of each objective on the pseudo-front, and the reference point is $(1,1,1)$, following~\cite{wang2024mofae,li2019quality};
\item inverted generational distance (IGD) to the exact front: the mean Euclidean distance from each exact-front point to the nearest point of the run front, on the raw objectives, which all lie in $[0,1]$;
\item percentage of dominated points;
\item best $f_1$ and $f_2$ at the sizes optimized by PLS, where two values are tied if they differ by at most $10^{-12}$ (that is, only by floating-point error);
\item HV loss relative to the exact front;
\item multiplicity, the size of a greedy family of minimal sufficient sets with pairwise Jaccard $<0.5$, where a sufficient set is minimal if none of its evaluated proper subsets is sufficient;
\item redundancy, the share of sufficient sets whose removal does not lower the level;
\item word-level F1~\cite{deyoung2020eraser} against expert spans, the harmonic mean of the share of explanation words that the experts marked and the share of expert words that the explanation covers.
\end{itemize}
Because the pseudo-front pools all methods, adding or removing a method changes absolute HV values, but paired comparisons are always made on the same pseudo-front. HV is computed on the objectives that the evolutionary methods optimize, and it measures how well a method covers the trade-off between them, not faithfulness under an independent criterion. PLS optimizes one objective at a few sizes and LIME optimizes none, so part of their gap is coverage, which the comparison per size isolates.

\paragraph{Statistics} The author is the unit of analysis. Per post, values are the median over optimizer seeds, which are averaged first per author and detector seed and then over detector seeds. Methods are compared with two-sided paired Wilcoxon signed-rank tests, in which zero differences are split between the two signs. Holm correction is applied within each family, defined as the comparisons of one reference method against all others on one metric. The effect size is the matched-pairs rank-biserial correlation $r$, computed with the same treatment of zeros, so that ties shrink it toward zero. Friedman and Nemenyi tests compare all methods jointly~\cite{derrac2011tutorial}. Confidence intervals come from 2,000 bootstrap resamples of authors and detector seeds. Correct and wrong predictions are compared with within-author permutation tests.

\paragraph{Research questions}
\begin{itemize}
\item \textbf{RQ1:} Which search method best covers the trade-off between sufficiency, comprehensiveness and size at equal budget, and does the answer hold on long documents from a public benchmark?
\item \textbf{RQ2:} How many near-disjoint minimal sufficient explanations does a post admit, and how does CT change this?
\item \textbf{RQ3:} How does faithfulness relate to plausibility?
\end{itemize}

\section{Results}\label{sec:results}

\subsection{RQ1: Search quality at equal budget}\label{sec:rq1}
\begin{figure}[tbp]
\centering
\maybeincludegraphics[width=0.85\textwidth]{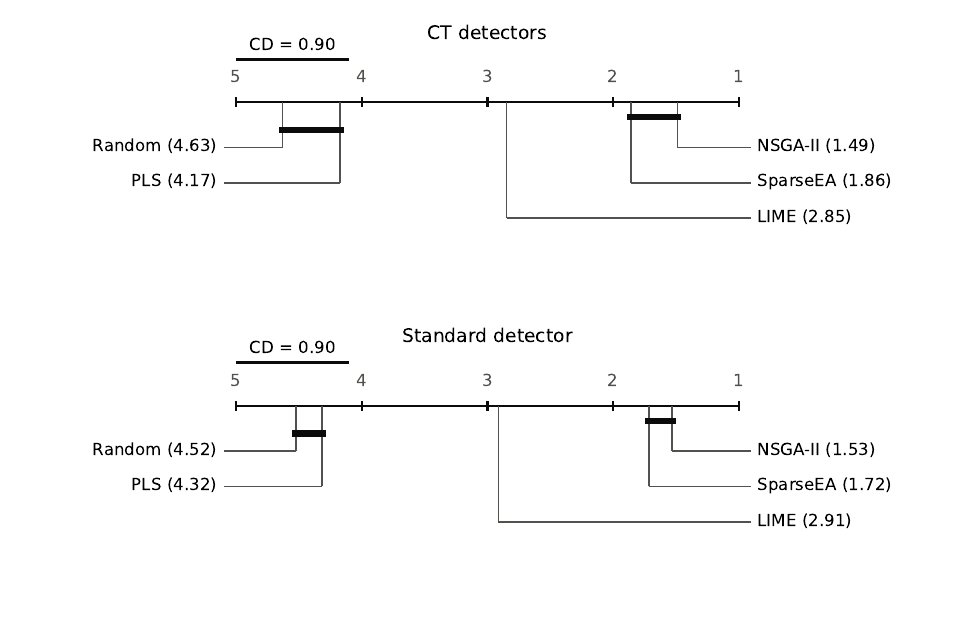}
\caption{Critical-difference diagram of hypervolume ranks (Friedman and Nemenyi, $\alpha=0.05$, 46 authors). Methods joined by a bar are not significantly different. PLS$^{\ast}$ is excluded because its budget differs.}\label{fig:cd}
\end{figure}

\begin{figure}[tbp]
\centering
\maybeincludegraphics[width=0.75\textwidth]{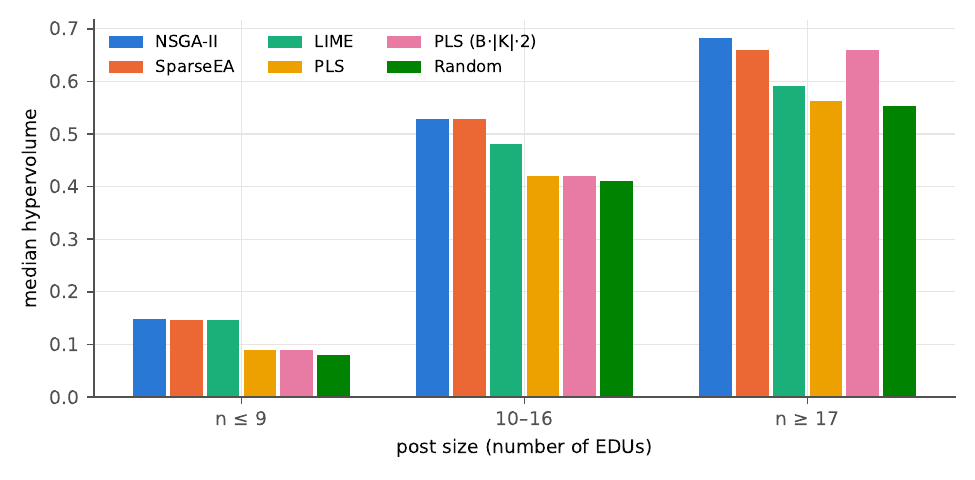}
\caption{Median hypervolume by post size (number of EDUs), CT detectors.}\label{fig:hvn}
\end{figure}

NSGA-II obtained the highest HV and the best mean rank (Table~\ref{tab:hv}). Its advantage over LIME, PLS, PLS$^{\ast}$ and random search was significant after Holm correction ($p<10^{-6}$) and consistent across authors ($r\geq 0.88$), whereas NSGA-II and SparseEA did not differ significantly (median difference below $10^{-3}$, 95\% CI 0.0000--0.0002, $p=0.064$). The Nemenyi test separated three groups (Fig.~\ref{fig:cd}): NSGA-II and SparseEA, then LIME, then PLS and random search, which were not distinguishable from each other. The same ordering held for the detector trained without CT. The advantage grew with post length (Fig.~\ref{fig:hvn}): for posts with more than 16 units, NSGA-II reached a median HV of 0.68, compared with 0.66 for PLS$^{\ast}$, 0.59 for LIME and 0.56 for PLS at equal budget. On exact-reference posts, where recovering the exact front is not trivial, the median IGD to it was 0.002 for NSGA-II, 0.0015 for SparseEA, 0.007 for LIME and 0.085 for PLS. Between NSGA-II and each of PLS, LIME and random search, the median percentage of dominated points was zero in both directions.

\begin{table}[tbp]
\centering
\caption{Hypervolume (author-level mean, 95\% bootstrap CI), Friedman mean rank and median paired advantage of NSGA-II over each method (rank-biserial $r$ in parentheses), CT detectors. Two-sided Wilcoxon tests with Holm correction: all advantages are significant ($p<10^{-6}$) except over SparseEA ($p=0.064$; mean difference 0.002). PLS$^{\ast}$ is PLS at its original budget $B\cdot|K|\cdot 2$. SIS and beam search stop on their own, after a median of 81 and 104 queries, and were not part of the rank tests.}\label{tab:hv}
\begin{tabular}{lcccc}
\toprule
Method & HV & 95\% CI & Mean rank & NSGA-II advantage\\
\midrule
NSGA-II & 0.344 & 0.289--0.397 & 1.49 & --\\
SparseEA & 0.342 & 0.288--0.394 & 1.86 & $<0.001$ (0.31)\\
LIME & 0.330 & 0.277--0.380 & 2.85 & $+0.012$ (0.88)\\
PLS$^{\ast}$ & 0.309 & 0.256--0.359 & -- & $+0.031$ (0.93)\\
PLS ($B$) & 0.295 & 0.244--0.344 & 4.17 & $+0.043$ (1.00)\\
Random & 0.283 & 0.232--0.331 & 4.63 & $+0.049$ (1.00)\\
SIS & 0.261 & 0.215--0.305 & -- & $+0.076$ (1.00)\\
Beam search & 0.256 & 0.212--0.302 & -- & $+0.061$ (0.97)\\
\bottomrule
\end{tabular}
\end{table}

\paragraph{Results by regime} Because the overall results average over posts of different difficulty, Table~\ref{tab:regimes} breaks them down by regime (62\%, 21\% and 17\% of post--detector pairs). On enumerable posts, NSGA-II recovered the exact front in 270 of the 271 post--detector pairs, taking the median over seeds, and in 99\% of individual runs. When the whole space fits in the initial population ($n\leq 5$, most enumerable posts), its duplicate elimination exhausts the space and stops the run after $2^n-1$ queries, the cost of enumeration. For $6\leq n\leq 9$, however, it still spends the full budget, whereas enumeration needs 63--511 queries. SparseEA and LIME reached the exact front in 91\% and 79\% of these posts, and PLS in 21\%, because it spends its budget on fixed sizes.

Where enumeration exceeds the budget, the advantage of NSGA-II over LIME and PLS became larger and consistent across authors (Table~\ref{tab:regimes}). On exact-reference posts its 90th-percentile HV loss to the exact front was 0.007, compared with 0.166 for LIME. On large posts there was no clear difference from PLS$^{\ast}$, which spent eight times as many queries (median difference 0.010, 95\% CI $-0.001$ to 0.017). The same pattern held for the standard detector. Beam search came close to NSGA-II on enumerable posts, where it scored above PLS (0.204 and 0.178), but it fell behind on longer ones and had the lowest HV on large posts (0.209). SIS stayed behind NSGA-II in every regime.

The explanation that would be shown also depends on the regime. NSGA-II returned the same knee in all 30 seeds for 88\% of enumerable posts but 6\% of large ones (mean pairwise Jaccard 0.97 and 0.67). Its knee coincided with LIME's in 91\% of runs on enumerable posts but 13\% on large ones.

\begin{table}[tbp]
\centering
\caption{Results by regime (enumerable $n\leq 9$, exact-reference $10\leq n\leq 16$, large $n\geq 17$), CT detectors: post--detector pairs (authors), author-level mean HV of NSGA-II, and median paired difference of NSGA-II against each method, with rank-biserial $r$ in parentheses. PLS$^{\ast}$ is PLS at its original budget $B\cdot|K|\cdot 2$. Two-sided Wilcoxon tests with Holm correction: all differences are significant ($p<0.01$) except against PLS$^{\ast}$ ($p=0.12$; 95\% CI of the median difference $-0.001$ to 0.017) and SparseEA ($p=0.99$; $-0.004$ to 0.004) on large posts. Differences shown as 0.000 are below 0.0005. On enumerable posts the median difference to LIME rounds to zero (mean 0.0005).}\label{tab:regimes}
\small
\begin{tabular}{lccc}
\toprule
 & $n\leq 9$ & $10\leq n\leq 16$ & $n\geq 17$\\
\midrule
Pairs (authors) & 271 (41) & 91 (21) & 73 (20)\\
HV of NSGA-II & 0.218 & 0.531 & 0.643\\
\midrule
vs.\ SparseEA & $+0.000$ (0.46) & $+0.001$ (0.80) & $0.000$ ($-0.01$)\\
vs.\ LIME & $+0.000$ (0.65) & $+0.031$ (1.00) & $+0.067$ (0.81)\\
vs.\ PLS & $+0.031$ (0.99) & $+0.067$ (1.00) & $+0.063$ (1.00)\\
vs.\ PLS$^{\ast}$ & $+0.031$ (0.99) & $+0.067$ (1.00) & $+0.010$ (0.49)\\
vs.\ SIS & $+0.017$ (0.94) & $+0.144$ (1.00) & $+0.133$ (0.99)\\
vs.\ beam search & $+0.000$ (0.80) & $+0.080$ (1.00) & $+0.485$ (1.00)\\
\bottomrule
\end{tabular}
\end{table}

\paragraph{Additional baselines} On the 55 posts with $n\geq10$, SMS-EMOA matched NSGA-II (HV 0.576 and 0.575, respectively; $p=0.61$; median HV loss to the exact front 0.0001 and 0.0003), so the advantage is not specific to the selection of NSGA-II. In contrast, size-bounded enumeration, which covers every single unit and every pair on posts of up to about 30 units, obtained a much lower HV. NSGA-II outperformed it by 0.10 overall ($r=0.99$, $p<10^{-5}$), by 0.056 on exact-reference posts (median loss to the exact front 0.015) and by 0.18 on large posts, where it scored below random search.

We also gave the baselines more room on the 164 post--detector pairs with $n\geq10$ (five optimizer seeds). NSGA-II still outperformed LIME with twice the budget (median author-level difference 0.026, $r=0.88$), PLS with twice the budget (0.054) or over all sizes at equal budget (0.063), and random search over all sizes instead of sparse masks (0.061; all $p_{\text{Holm}}<10^{-5}$). Only PLS$^{\ast}$ came close on large posts (0.011, $p_{\text{Holm}}=0.09$), as in Table~\ref{tab:regimes}. On exact-reference posts, NSGA-II stayed 0.002 below the exact front, compared with 0.015 for LIME with twice the budget. Initializing NSGA-II over all sizes did not change its HV ($p_{\text{Holm}}=0.62$).

To separate coverage from search quality (Section~\ref{sec:design}), we also compared the best $f_1$ and $f_2$ at the sizes PLS searches (Fig.~S6 of the supplementary material). Against PLS at equal budget, NSGA-II tied in about 80\% of (post, seed, size) cases, was better in 12--15\% and worse in 5--9\%. The author-level difference was not significant for $f_1$ and favored NSGA-II for $f_2$ ($p<10^{-3}$). Against PLS$^{\ast}$, which spends several times as many queries at those sizes, NSGA-II tied in 82--86\% of cases, was worse in 14--18\% and better in under 1\%. The author-level difference favored PLS$^{\ast}$ for both objectives ($r=0.77$--$0.79$, $p<10^{-4}$), although the median difference was below $10^{-4}$. At equal budget, NSGA-II matches PLS at the sizes PLS searches and also returns the rest of the front. Given four to eight times the queries, however, PLS finds slightly better explanations at its own sizes.

\paragraph{Joint evidence} Greedy methods could be expected to lose more when several spans are needed together. A span is joint-only if it can be removed alone without lowering the level although removing all spans lowers it. Grouping posts by whether they had such a span showed no significant interaction between method and joint evidence (all interactions $p>0.1$; Section~S2 of the supplementary material).

\subsection{RQ2: Multiplicity of explanations and counterfactual training}\label{sec:ct}
Because half of the CT copies keep a single clause with the full label (Section~\ref{sec:deletion}), CT may change which subsets count as sufficient. Table~\ref{tab:structure} therefore reports the structure of the evidence for the CT and standard detectors on the same posts. With either detector, most posts admitted several near-disjoint minimal sufficient sets. This was not an effect of the lowest level alone, since with CT the share was 82\%, 75\% and 46\% for predicted levels 1, 2 and 3, and without CT 46\%, 65\% and 55\%.

\paragraph{Prediction without text} A subset can only be meaningful evidence if the detector needs some text to reach its level. To test this, we removed every unit. The three standard detectors then lowered their level for every post. The CT detectors did not lower it in 53\% of post--detector pairs (42\%, 51\% and 66\% for the three seeds), and in 88\%, 31\% and 0\% of the pairs predicted at levels 1, 2 and 3. They predicted the same level in 40\% of pairs and a higher one in 13\%, almost all for the third seed, which with no text predicted a higher level than for the full post in a third of its pairs. Whenever the level does not drop without text, almost any clause counts as sufficient, which inflates the multiplicity. Without them, the share of posts with at least two near-disjoint minimal sufficient sets was 65\% (95\% CI 54--76\%) with CT, compared with 47\% (35--58\%) for the three standard detectors on the same posts (mean per post; $p<10^{-4}$, 37 authors). With the first standard detector alone, the share was 55\% ($p=0.006$). Most posts still admitted several explanations, but the gap between the detectors was smaller.

\paragraph{What the sets are} Many of these sets share no unit, since 51\% (49--54\%) of posts without CT and 75\% with CT had two with no unit in common. However, they keep the level on their own and need not be equally important. Two or more near-disjoint sets that were both sufficient and necessary appeared in only 20\% (16--22\%) of posts without CT and 18\% with CT. The sets also come mostly from enumeration; few lie on the front. Two or more of them lay on the exact Pareto front in 12\% (11--14\%) and 23\% of posts, respectively, because the front keeps only non-dominated sets.

\begin{table}[tbp]
\centering
\caption{Evidence structure for the CT and standard detectors on the same posts. Multiplicity and redundancy use the exact enumeration ($n\leq 16$), where each subset counts once. A joint-only span can be removed alone without lowering the level although removing all spans lowers it; requiring this of every span gives 25\% and 27\% ($p=0.79$). Multiplicity includes the posts whose level the CT detectors do not lower without any text, which are excluded in the text. The $p$-values are from paired Wilcoxon tests at author level. The standard column is the first standard detector (seed 0); Section~\ref{sec:ct} gives the range over three.}\label{tab:structure}
\small
\begin{tabular}{@{}>{\raggedright\arraybackslash}p{8.2cm}ccc@{}}
\toprule
Measure & CT & Standard & $p$\\
\midrule
Posts with $\geq 2$ near-disjoint minimal sets & 76\% & 55\% & $<10^{-4}$\\
Median number of near-disjoint minimal sets & 3 & 2 & $<10^{-6}$\\
Median redundancy of distinct sufficient sets & 0.50 & 0.05 & $<10^{-7}$\\
Multi-span posts with at least one joint-only span & 53\% & 60\% & 0.14\\
Median share of single units that are sufficient & 50\% & 24\% & $<10^{-8}$\\
Mean share of random subsets of at most $n/4$ units that are sufficient & 54\% & 38\% & $<10^{-7}$\\
\bottomrule
\end{tabular}
\end{table}

Much of this multiplicity reflects how little of a post the detector needs. In the exhaustive archives, a random subset of at most a quarter of the units was sufficient in 54\% of cases with CT and 38\% without, and a random single unit in 51\% and 31\%. Over-predicted levels play a minor role, since only 5\% (CT) and 4\% (standard) of sufficient subsets raised the predicted level, and requiring the exact level still left 71\% and 56\% of posts with at least two near-disjoint minimal sets ($p<10^{-3}$ between detectors).

Redundancy, in contrast, is largely a product of CT, since removing a distinct sufficient set left the level unchanged in a median of 50\% of sets for the CT detectors but only 5\% for the standard detector. The share of multi-span posts with at least one joint-only span did not differ significantly between detectors, also when every span had to be joint-only.

CT did not change the size of the knee significantly (2.3 versus 2.0; $p=0.73$), and knee content changed about as much as between two CT seeds. On the same post, CT and standard knees had a median Jaccard similarity of 0.56 (identical in 28\% of cases), compared with 0.60 between CT seeds ($p=0.52$) and 0.24 for random masks of the same sizes. The cross-validated macro-F1 was two points lower with CT (0.704 versus 0.723), which is within the variation between folds. On the 475 held-out posts, it was 0.77--0.79 for the three standard detectors and 0.75--0.78 for the CT detectors, which shows no clear cost in accuracy. The conclusions about algorithms (RQ1) held for both detectors. Among the structural indicators, multiplicity and joint-only evidence hold for both detectors, whereas redundancy depends on how the detector is trained.

\subsection{RQ3: Faithfulness versus plausibility}
\begin{figure}[tbp]
\centering
\maybeincludegraphics[width=\textwidth]{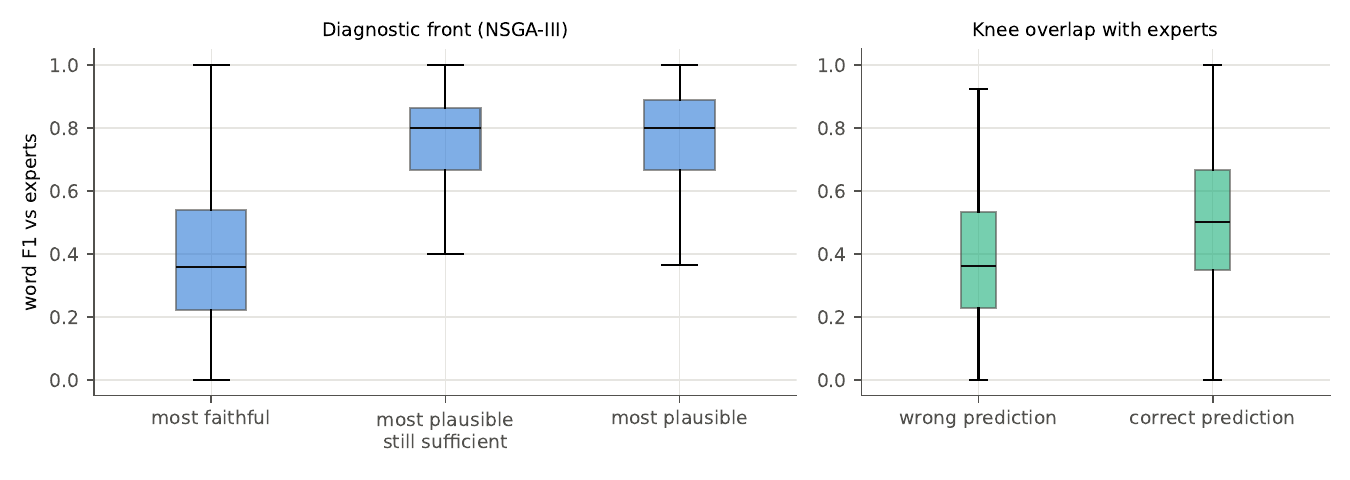}
\caption{Left: word F1 against expert spans on the four-objective diagnostic fronts. Right: knee overlap with expert spans for wrong and correct predictions.}\label{fig:plaus}
\end{figure}

The knee overlapped more with expert spans when the detector was correct (word F1 0.50 versus 0.36), consistently across detector seeds (within-author permutation $p=0.026$, 0.007 and 0.006, uncorrected and reported per seed because the seeds explain the same posts; Fig.~\ref{fig:plaus}). On the four-objective diagnostic fronts, the most faithful explanation reached a median word F1 of 0.36, while the most plausible one reached 0.80 and remained sufficient. Moving to the most plausible sufficient explanation raised word F1 by a median of 0.37 per post (author-level mean 0.35, 95\% CI 0.31--0.39). We also compared the most faithful point with the most plausible point on the front, which was itself sufficient in 95\% of runs. The latter raised the mean of $f_1$ and $f_2$ by an author-level mean of 0.15 (0.12--0.19), although the median post lost only 0.007, which shows that the cost is concentrated in a minority of posts. For the standard detectors, which need text to reach their level, the expert spans alone kept the predicted level in 95--97\% of posts and lowered it when removed in 69--72\%, with a median of one unit. Expert-like evidence is thus usually sufficient for the detector, but removing it changes the prediction less than removing the most faithful set. Human rationales are not necessarily sufficient for standard models~\cite{carton2020rationales}, but this was not the case here for either detector, and for the standard detectors the expert spans were sufficient far more often than a random single unit (31\%; Section~\ref{sec:ct}).

\subsection{Robustness}
Rescoring every run's knee with two deletion operations the optimizer never saw (deleting the text, or replacing it with the mask token) largely preserved the method ranking (Fig.~S4 of the supplementary material; Kendall's $\tau=0.8$). PLS and random search stayed fourth and fifth. The three leading methods had close mean ranks, and their order depended on the operation: LIME ranked first when the text was deleted and SparseEA when it was replaced with the mask token, with NSGA-II third in both cases. Knees kept the predicted level in 99\% (deletion) and 95\% (mask token) of cases. Their mean of $f_1$ and $f_2$ was 0.011, compared with 0.56 for random masks of the same size.

\paragraph{ERASER metrics} In probability, the NSGA-II knee had a sufficiency of $-0.035$ (keeping only the knee slightly increased the probability of $\yhat$) and a comprehensiveness of 0.68, compared with 0.34 and 0.21 for random masks of the same size. Comparisons between methods at the knee and over the PLS sizes are reported in Section~S7 of the supplementary material.

\paragraph{Deletion and insertion curves} The area over the perturbation curve (AOPC)~\cite{samek2017evaluating,deyoung2020eraser} is a criterion that no method optimizes directly. Ranking units by their frequency on the front of a single NSGA-II run outperformed a ranking derived from LIME's top-$k$ selections at the same budget, for both deletion and insertion and under the optimized and an unseen deletion operation ($p_{\text{Holm}}\leq2\times10^{-6}$; Section~S6 of the supplementary material).

\paragraph{Further checks} The knee found with one CT detector also preserved the prediction of the other two CT detectors in 97\% of cases, compared with 60\% for random masks of the same size (Section~S4 of the supplementary material). The method ranking was identical for $\lambda=0.05$, 0.1 and 0.2, and population size had little effect on NSGA-II (Section~S3). On posts with an exact front, an average of 36\% of the minimal sufficient sets of a post were also necessary with CT and 55\% without, so sufficiency alone does not show which units the prediction depends on. Unit importance derived from the fronts agreed with expert units (area under the ROC curve 0.89, 95\% CI 0.86--0.92). On the longest posts, NSGA-II had not always saturated within $B$ (Section~S1). An NSGA-II run with a filled cache took a median of 0.13~s (1.4~s with an empty cache), compared with 1.5~s for PLS and 6.3~s for PLS$^{\ast}$ (Fig.~S5).

\subsection{RQ1 on long documents: a public benchmark}\label{sec:movies}
On ERASER Movies (Table~\ref{tab:movies}), SparseEA again produced the best fronts, but the ranking of the two evolutionary algorithms reversed. SparseEA obtained the highest HV and outperformed NSGA-II, LIME, PLS and random search ($p_{\text{Holm}}<10^{-13}$). Its median advantage over NSGA-II (0.142) is the median over reviews of the mean over detectors, 0.03--0.06 per detector, with SparseEA better on 75--84\% of reviews. NSGA-II outperformed LIME only slightly ($+0.057$, $r=0.25$, $p_{\text{Holm}}=0.032$), and the Nemenyi test did not separate them. With twice the budget, LIME matched NSGA-II (detector seed 0, three optimizer seeds; median difference $-0.016$, $p_{\text{Holm}}=0.41$) but stayed well below SparseEA (0.21, $r=0.94$), as did random search over all sizes and PLS with twice the budget (0.32 and 0.40). NSGA-II reached the level of random search on 44\% of review--detector pairs, compared with 5\% for SparseEA. In those cases the front of NSGA-II contained no necessary set. On long, redundant reviews, a median of 59\% of single EDUs were sufficient on their own, so sufficiency was easy to achieve, whereas changing the predicted class required removing many of the right units. SparseEA scores every unit before searching and biases variation toward informative units, which may help on this problem.

The longest clinical posts point the same way, but there are few of them. SparseEA had a higher hypervolume than NSGA-II in 0, 21, 24 and 18 clinical post--detector pairs with $n\leq9$, 10--16, 17--30 and more than 30 units, a lower one in 23, 62, 26 and 5, and the same in the other 256. Only the last group, which has at most eight posts per detector, favors SparseEA. In Movies, SparseEA was better in 77--84\% of reviews in every quartile of $n$, so its share did not grow with length. The two datasets also differ in detector, task and deletion operation, so length is not isolated as the cause.

Part of NSGA-II's failure on long reviews comes from its sparse initialization, which never samples masks with more than 30\% of the units. In a post hoc check on all 100 reviews and the three detectors, with the same seeds and budget, initializing over all sizes raised the HV of NSGA-II from 0.44 to 0.58 ($r=0.40$--$0.57$, $p_{\text{Holm}}<10^{-3}$ for each detector). It also cut the share of reviews at the level of random search from 44\% to 4\%. The median gain was large for one detector (0.22) and below 0.004 for the other two, which suggests that the change mainly helps on the reviews where NSGA-II had failed. Even with full initialization, however, NSGA-II stayed below SparseEA (median difference 0.05--0.07, $r=0.64$--$0.84$, $p_{\text{Holm}}<10^{-7}$). Initialization accounts for 72\% of the mean gap (66--76\% per detector), and we did not isolate the cause of the rest, because the two algorithms also differ in unit scores, variation and survival. The main runs keep the sparse initialization.

The other findings carried over. Rescored with operations the optimizer never saw, the ranking of knee fidelity was preserved under attention masking ($\tau=1$) and changed by one swap under the mask token ($\tau=0.8$). Knees kept the predicted class in 99.6\%, 98.3\% and 87.9\% of cases. In probability, the knee had a comprehensiveness of 0.44, compared with 0.05 for random masks of the same size. LIME's knee obtained the best fidelity, but knee fidelity ignores size, and this knee kept a median of 53 of 82 units. Multiplicity was high, since reviews admitted a median of 69 near-disjoint minimal sufficient sets, with a median size of one EDU, and 91\% of the sufficient evaluations in the search archives were redundant. All three detectors classified an empty review as negative, which was also the predicted class of 45\% of review--detector pairs, but those reviews did not admit more distinct sets (median 60, compared with 75 for reviews predicted positive). Joint-only rationales were rare (at least one in 2.7\% of reviews, compared with 53\% of multi-span posts in the clinical data, and 1.7\% against 25\% when every rationale had to be joint-only). Against the human rationales, the knees of SparseEA and LIME reached a word F1 of 0.44 and 0.43, and that of NSGA-II 0.34, and the most plausible solution on the diagnostic fronts remained sufficient in every case. With two to four errors per detector, correct and wrong predictions could not be compared.

\begin{table}[tbp]
\centering
\caption{ERASER Movies (100 reviews, three CT detectors, five optimizer seeds): hypervolume (mean over reviews, 95\% bootstrap CI), Friedman mean rank, median paired advantage of SparseEA (rank-biserial $r$), share of review--detector pairs at the level of random search (HV within 0.02), median knee size (of a median of 82 EDUs) and word F1 of the knee against human rationales. SIS and beam search were not part of the rank tests. $^{\dagger}$Post hoc check: NSGA-II initialized over all sizes; the advantage of SparseEA is the range over the three detectors.}\label{tab:movies}
\footnotesize\setlength{\tabcolsep}{3pt}
\begin{tabular*}{\textwidth}{@{\extracolsep{\fill}}lcccccc@{}}
\toprule
Method & HV & Rank & SparseEA adv. & At random & Knee size & Knee F1\\
\midrule
SparseEA & 0.628 (0.587--0.667) & 1.17 & -- & 5\% & 23 & 0.44\\
NSGA-II & 0.439 (0.372--0.512) & 2.30 & $+0.142$ (0.89) & 44\% & 13 & 0.34\\
LIME & 0.381 (0.336--0.430) & 2.65 & $+0.266$ (0.99) & 22\% & 53 & 0.43\\
PLS & 0.225 (0.181--0.271) & 4.34 & $+0.433$ (1.00) & 80\% & 34 & 0.36\\
Random & 0.191 (0.147--0.239) & 4.54 & $+0.473$ (1.00) & -- & 14 & 0.26\\
SIS & 0.134 & -- & -- & -- & -- & --\\
Beam search & 0.043 & -- & -- & -- & -- & --\\
\midrule
NSGA-II$^{\dagger}$ & 0.58 & -- & $+0.05$--$0.07$ & 4\% & -- & --\\
\bottomrule
\end{tabular*}
\end{table}

\section{Discussion}\label{sec:discussion}

\paragraph{Implications for explanation methods} Clause-level units make most posts small enough to enumerate, and for those posts search adds nothing, because the exact front can be obtained directly. NSGA-II also recovered it, but at the same cost as enumeration only when $n\leq 5$, whereas for $6\leq n\leq 9$ it spent the whole budget. We therefore recommend a hybrid that enumerates when $2^n-1\leq B$ and runs the evolutionary search otherwise. On our data the hybrid gave the same HV as NSGA-II everywhere while spending 28\% fewer queries.

The evolutionary contribution lies in the remaining 38\% of posts, where enumeration exceeds the budget. There, NSGA-II outperformed LIME and PLS even when they received twice the budget. Only PLS$^{\ast}$, with eight times the budget, showed no clear difference from NSGA-II on large posts, and it found slightly better explanations at its own fixed sizes. Because LIME scored close to NSGA-II on single knees and on small posts, the main advantage of the evolutionary approach lies in the set of solutions it returns on larger posts. This advantage is not specific to NSGA-II, since SMS-EMOA matched it, whereas enumerating every small subset under the same budget did not. The front also yields unit frequencies whose ranking, from a single run, outperformed one derived from LIME's selections on deletion and insertion curves at the same budget.

The better of the two evolutionary algorithms was not the same everywhere. NSGA-II and SparseEA performed similarly on short posts, but SparseEA achieved higher HV on the few clinical posts with more than 30 units and, by a wider margin, on movie reviews. This is an instance of the scalability challenge identified for evolutionary explanation methods~\cite{zhou2025roadmap}. Our recommendation has three tiers: enumerate when $2^n-1\leq B$, use either algorithm for moderate $n$, and use SparseEA for long documents. A denser initialization makes NSGA-II reliable on Movies but does not close the gap there, and on the longest clinical posts SparseEA still won 21 of 23 pairs against NSGA-II with full initialization.

\paragraph{Clinical use} A front supports two complementary views: the knee as the recommended explanation, and the minimal sufficient-and-necessary set. The frequency with which a unit appears on the front, together with template-based text generated from the front and from the enumerated minimal sets, gives a summary that is consistent with the search results for the stated objectives, detector and removal operator. Fig.~\ref{fig:edus} illustrates this summary on an invented post. On long posts the knee changes between runs (Section~\ref{sec:rq1}), so a deployed system should fix the seed or show the knee that recurs most often across runs.

The predicted level is behavior, and the knee combines ``planning how to say goodbye'' and ``Last week I gave away my guitar''; the second clause alone is the minimal sufficient-and-necessary set, since keeping it preserves the level and removing it lowers the prediction to ideation. Two other minimal sufficient sets, disjoint from it, would also preserve the prediction when kept alone: the planning clause alone, and ``But every night I lie awake'' with ``and wrote letters to my parents'' (Fig.~\ref{fig:edus}b). A moderator would see the two knee clauses highlighted, the guitar clause marked as necessary, a note that a different pair of clauses would also suffice on its own, without the rest of the post, and a reminder that the explanation describes the model, not the person. The example is also an audit of the detector. Taken alone, the guitar clause contains no suicidal expression, so it does not fit the definition of behavior, yet the detector assigns that level to it. This may be related to the CT copies that keep a single clause.

Several explanations must not be read as several reasons for concern. Because a random single clause is often sufficient on its own (Section~\ref{sec:ct}), more explanations mean neither more risk nor more certainty.

Because front frequencies are unsigned, we also report the direction of each clause. Removing the guitar clause or the planning clause cut the probability of behavior by 0.39 and 0.22, whereas removing the ideation statements at the start of the post raised it slightly (by 0.03--0.05), because they point to a lower level. The protective statement ``and she is the only reason'' had almost no effect (+0.01) and appears in no minimal set. Showing this direction next to the highlights keeps readers from taking every selected or nearby clause as a risk factor. In all cases, explanations must be presented as decision support and not as clinical judgment.

\paragraph{Reliability} Explanations of wrong predictions overlap less with expert evidence (RQ3), but a reader cannot tell which case applies. In an exploratory comparison, the knee was slightly less comprehensive for wrong predictions (within-author permutation $p=0.023$, uncorrected), while multiplicity, knee size and front size did not differ significantly. Front features are therefore not reliable warnings of detector errors, and the explanations should not be read as evidence that a prediction is correct.

\paragraph{Counterfactual training} CT is the standard remedy for OOD deletion, but our results show that, when units are clauses, it changes which subsets count as sufficient and what the detector predicts without any text. Studies that combine CT with coarse units should report both, for detectors with and without CT.

\paragraph{Limitations} The clinical findings rest on one dataset and one detector architecture, in English Reddit text only. The public benchmark supports the generality of the method, not its clinical usefulness. On that benchmark the detector makes only two to four errors, and the reviews, which have been public since 2004, may have been seen in pre-training without labels. The removal operator also differs from the clinical study, although both detectors are trained with the operator used to explain them.

Of the expert spans, 28\% did not align with a single EDU, which bounds the achievable plausibility. The CT recipe uses the sparsity levels of Hase et al. over units instead of tokens, while epochs and learning rate were matched to the standard detector. Each masked copy keeps the label of the full post, so CT also trains the detector to preserve that label from fragments that may lack the evidence, which raises the share of sufficient subsets and the redundancy of the CT detectors. MentalRoBERTa was pre-trained on mental-health subreddits and may have seen held-out posts without labels. Posts predicted at the lowest level receive no explanation, because every subset preserves that level, and missed risk, which we consider the costliest error clinically, is left unexplained. This affected 4--6 of the 150 selected posts, all with a gold level of at least 1, for the CT detectors and 3 for the standard detector. Posts rated too low do receive an explanation, but it supports the lower level. People who express distress indirectly, without the explicit statements that define the levels, may be rated too low or receive no explanation. Because every selected post has a gold level of at least 1, false alarms on posts without risk were not studied. The analysis did not consider the sex, gender or age of the authors of the posts, so differences between groups were not examined. We did not evaluate the explanations with clinicians, and their clinical usefulness remains untested.

\section{Conclusion}\label{sec:conclusion}
We cast evidence extraction for an ordinal suicide-risk detector as tri-objective search over elementary discourse units. Clause-level units are meant to keep explanations readable and make the exact Pareto front available for most posts. When enumeration fits the budget, it should be used, and NSGA-II recovered the same exact front. When it does not, NSGA-II and SparseEA outperformed LIME and PLS, the strongest search method of Hase et al.~\cite{hase2021ood}, at equal query budget. We found no evidence that joint evidence affects greedy search more than other methods. On long public reviews SparseEA outperformed NSGA-II, and the longest clinical posts point the same way. Most posts with at most 16 units admitted several distinct explanations, each sufficient on its own to keep the predicted level, expert-like evidence was usually sufficient but not the most comprehensive, and counterfactual training doubled the share of single clauses that are sufficient. Because random clauses are often sufficient as well, several explanations should not be read as more risk or more certainty. Future work includes using RST nuclearity to guide the search, other languages and detectors, and a study with clinicians.

\section*{Ethics statement}
The dataset contains social-media posts about suicidal ideation, self-harm and related risk factors. It was provided by the challenge organizers~\cite{bigdatacup2026} and originates from The Hong Kong Polytechnic University, whose research defines the risk-level taxonomy used here~\cite{li2025protective,li2022benchmark}. The organizers report that the posts were collected from the r/SuicideWatch community on Reddit; they do not report ethics approval or consent for the original collection. User identifiers in the dataset are anonymized, and this work adds no identifying information. Under the data use agreement, all post content is treated as sensitive: no original or derived post text is reproduced, and the post in Fig.~\ref{fig:edus} was written by the authors for illustration. The study is a secondary analysis of these de-identified posts, obtained under a data use agreement signed with the data provider. The authors had no contact with the people who wrote them and collected no new data, so no institutional ethics approval was sought. This work is a research artifact for explaining detectors and is not a validated clinical tool; any clinical use would require human oversight and prospective validation. Explanations of a risk detector carry a dual-use risk: knowing which clauses drive a prediction could help someone phrase a post so that it escapes detection, and evidence extraction could support surveillance of individuals rather than care. False alarms also have a cost: a person flagged wrongly may receive unwanted contact, lose a post or face an emergency call, and each one adds to the workload of moderators. We therefore release no trained detectors, explain only the model's behavior on held-out research data, and intend the method for auditing detectors and supporting trained moderators or clinicians, not for automated decisions about individuals.

\section*{Data availability}
The data are available from the challenge organizers under a data use agreement that restricts use to non-profit research and education, requires citation of The Hong Kong Polytechnic University and prohibits transfer to third parties without prior written consent~\cite{bigdatacup2026}. Accordingly, no posts, annotations, derived texts, dataset identifiers, split lists or fine-tuned models are released. The code, configurations and the split-generation procedure are available at \url{https://codeberg.org/knodis/one-prediction-many-explanations}; results can be regenerated with a licensed copy of the dataset.

\section*{Declaration of competing interest}
The authors declare that they have no known competing financial interests or personal relationships that could have appeared to influence the work reported in this paper.

\section*{CRediT authorship contribution statement}
\textbf{V\'ictor Ramos-Osuna:} Conceptualization, Methodology, Software, Validation, Formal analysis, Investigation, Data curation, Visualization, Writing -- original draft. \textbf{Ra\'ul Lara-Cabrera:} Conceptualization, Resources, Supervision, Writing -- review \& editing, Funding acquisition. \textbf{Alberto D\'iaz-\'Alvarez:} Conceptualization, Resources, Supervision, Writing -- review \& editing.

\section*{Funding}
This study is supported by the Direcci\'on General de Investigaci\'on e Innovaci\'on Tecnol\'ogica de la Comunidad de Madrid (Orden 3177/2024) through the I+D Technological activities program (TEC-2024/COM-224). The funder had no role in the study design, the collection, analysis and interpretation of data, the writing of the report or the decision to submit the article for publication.

\section*{Acknowledgments}
We thank the organizers of the Explainable Suicide Risk Detection challenge and The Hong Kong Polytechnic University for providing the data set.

\section*{Declaration of generative AI and AI-assisted technologies in the manuscript preparation process}
The authors designed the methodology, planned the experimental code, and wrote the manuscript, using Claude (Anthropic) to assist with writing portions of the code, translating text drafted in Spanish into English, and refining, editing, and formatting the text. The authors reviewed, tested, and edited all material and take full responsibility for the content of the published article.

\bibliographystyle{plainnat}
\bibliography{refs}

\clearpage
\setcounter{section}{0}
\setcounter{figure}{0}
\setcounter{table}{0}
\renewcommand{\thesection}{S\arabic{section}}
\renewcommand{\thefigure}{S\arabic{figure}}
\renewcommand{\thetable}{S\arabic{table}}
\renewcommand{\theHsection}{S\arabic{section}}
\renewcommand{\theHfigure}{S\arabic{figure}}
\renewcommand{\theHtable}{S\arabic{table}}

\phantomsection
\section*{Supplementary material}
\addcontentsline{toc}{section}{Supplementary material}
This supplement reports additional analyses for the main text, which defines the notation, methods, detectors and statistical tests. CT: counterfactual training; EDU: elementary discourse unit; HV: hypervolume; PLS$^{\ast}$: PLS at its original budget.

\section{Budget use and convergence}
\begin{figure}[tbp]
\centering
\maybeincludegraphics[width=0.75\textwidth]{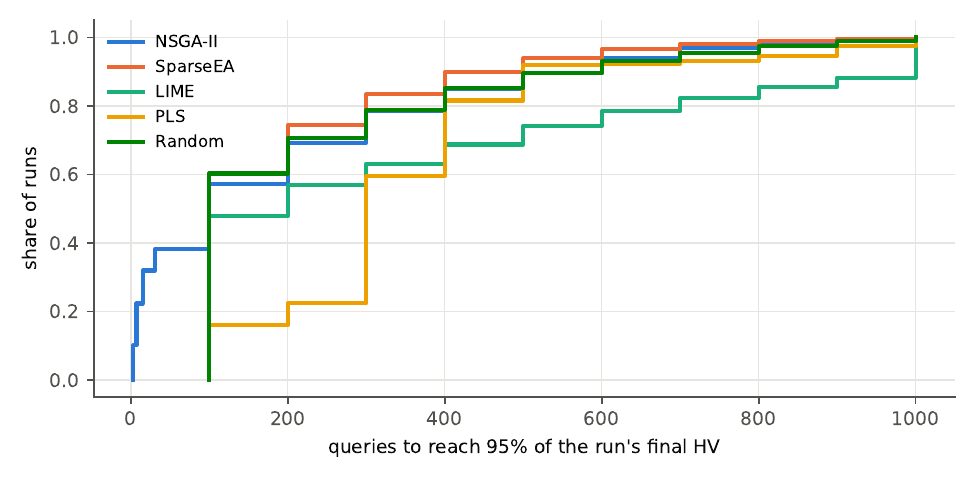}
\caption{Queries needed to reach 95\% of each run's final hypervolume (budget $B=1000$). A run that stagnates early converges quickly to a low value, so this figure complements, but does not replace, the final hypervolume.}\label{fig:evals}
\end{figure}

Apart from NSGA-II on the smallest posts, every population-based method, LIME and random search spent the full budget $B$, and PLS$^{\ast}$ spent a median of 4,000, 6,000 and 8,000 queries in the three regimes. SIS and beam search stop on their own and used a median of 20 and 15 queries on enumerable posts, 196 and 237 on exact-reference posts, and 900 and 1,000 on large posts. Fig.~\ref{fig:evals} shows when each run reached 95\% of its own final hypervolume. On large posts NSGA-II needed a median of 500 queries (90th percentile 800), SparseEA 400 (700) and LIME 900 (1,000). This measure rewards early stagnation, since a run that improves little converges quickly to a low value. It should be read together with the final hypervolume, which on large posts had a median of 0.68 for NSGA-II and 0.59 for LIME. That LIME was still improving at the end of the budget, and NSGA-II at the 90th percentile, suggests that a larger $B$ would help on the longest posts, where NSGA-II had not saturated within $B=1000$.

\section{Greedy search and joint evidence}
\begin{figure}[tbp]
\centering
\maybeincludegraphics[width=0.75\textwidth]{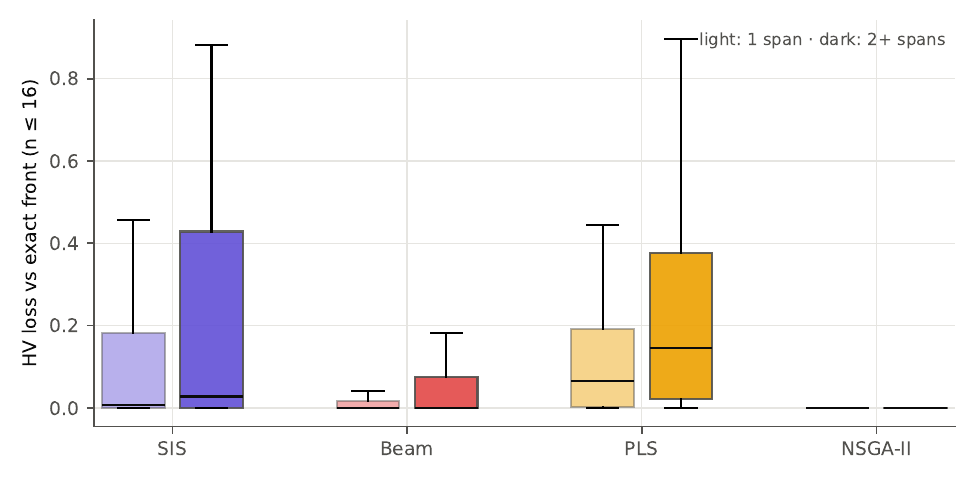}
\caption{Hypervolume loss against the exact front ($n\leq 16$) for posts with one expert span (light) and two or more (dark).}\label{fig:greedy}
\end{figure}

On posts with at most 16 units, NSGA-II and SparseEA had a median HV loss of 0 to the exact front. On posts with 10--16 units, where enumeration exceeds the budget, NSGA-II reached the exact front in 19\% of runs but its 90th-percentile loss stayed at 0.007. Recall of exact minimal sets had a median of 1.0 for every method, random search included, because minimal sets are small (main text, RQ2), and it does not separate methods. SIS lost 0.8\% of the exact HV on posts with one expert span and 2.8\% on posts with two or more, and averaged over bins of $n$ the gap between the two groups was 10 percentage points for SIS and 5 for beam search (Fig.~\ref{fig:greedy}). However, this gap is not specific to greedy search, since it was 9 points for random search and 5 for PLS, and the number of expert spans is only a proxy for joint evidence. We also grouped posts by a model-based indicator, namely whether they had a joint-only span, a span that can be removed alone without lowering the level although removing all spans lowers it. This grouping showed no significant interaction between method and joint evidence (regression of HV loss on method, joint evidence and post-size bin with author-clustered errors; all interactions $p>0.1$). Such spans were found in 53\% of multi-span posts with the CT detectors and in 60\% with the standard detector, on the same posts, a difference that was not significant ($p=0.14$). When every span of a post had to be joint-only, the shares were 25\% and 27\% ($p=0.79$). We therefore found no evidence that greedy methods lose more when the evidence is joint.

\section{Sensitivity to $\lambda$ and population size}
Each archive stores $p(x_z)$ and $p(x_{\bar z})$, and the level terms of $f_1$ and $f_2$ are integers, so every run can be rescored exactly at another $\lambda$ without new queries. At $\lambda=0.05$ and $\lambda=0.2$ the method ranking on the CT detectors was identical to that at $\lambda=0.1$ (Kendall's $\tau=1$). Across the three values of $\lambda$, NSGA-II outperformed LIME by a mean author-level difference of 0.014 (Table~1 of the main text gives medians), PLS by 0.049--0.050, PLS$^{\ast}$ by 0.035--0.036 and random search by 0.061--0.062 ($p_{\text{Holm}}<10^{-6}$, $r\geq0.87$), and its difference to SparseEA stayed below 0.002 ($p\geq0.06$). The union of minimal sufficient sets (median 3 per post) and redundancy (0.50) were unchanged, as expected, since sufficiency does not depend on $\lambda$.

Because this rescoring keeps the search fixed, we also reran NSGA-II and SparseEA on the 55 posts with $n\geq10$, where enumeration exceeds the budget and the result depends on the search (CT detector seed 0, five seeds per variant), with $\lambda\in\{0.05,0.2\}$ and with populations of 20 and 100. All runs were rescored at $\lambda=0.1$ and compared with the main runs of the same seeds. For NSGA-II, neither value of $\lambda$ nor a population of 20 changed the hypervolume significantly ($|\Delta|\leq0.002$, $p_{\text{Holm}}=0.64$). In contrast, a population of 100 lowered it by 0.006 ($p_{\text{Holm}}<10^{-4}$), as expected when a fixed budget allows fewer generations. For SparseEA, $\lambda$ had no significant effect, and a population of 100 gave a mixed result. The default population was better for most authors ($r=0.69$), while the mean HV was 0.015 higher with 100 ($p_{\text{Holm}}=0.003$). Every variant of both algorithms stayed above LIME and PLS on these posts. In the pilot, populations of 20, 50 and 100 reached 95\% of their final hypervolume after a median of 100 queries for both evolutionary methods.

\section{Agreement across detectors}
As a check that does not reuse the queried detector, we rescored the knee found with each CT detector using the other two, which the search never queried. Knees of NSGA-II, SparseEA and LIME preserved the other detector's prediction in 97\% of cases and their removal lowered it in 81--83\%, compared with 60\% and 26\% for random masks of the same size ($p<10^{-7}$). The gap was widest on large posts, with 97\% and 83\% for the knees and 50\% and 9\% for the random masks. The three methods did not differ significantly ($p>0.4$), consistent with the finding in the main text that a single knee does not separate them. The evidence found is therefore not specific to the detector that was searched, although the three detectors share architecture, data and training recipe.

\section{Additional figures}
\begin{figure}[tbp]
\centering
\maybeincludegraphics[width=\textwidth]{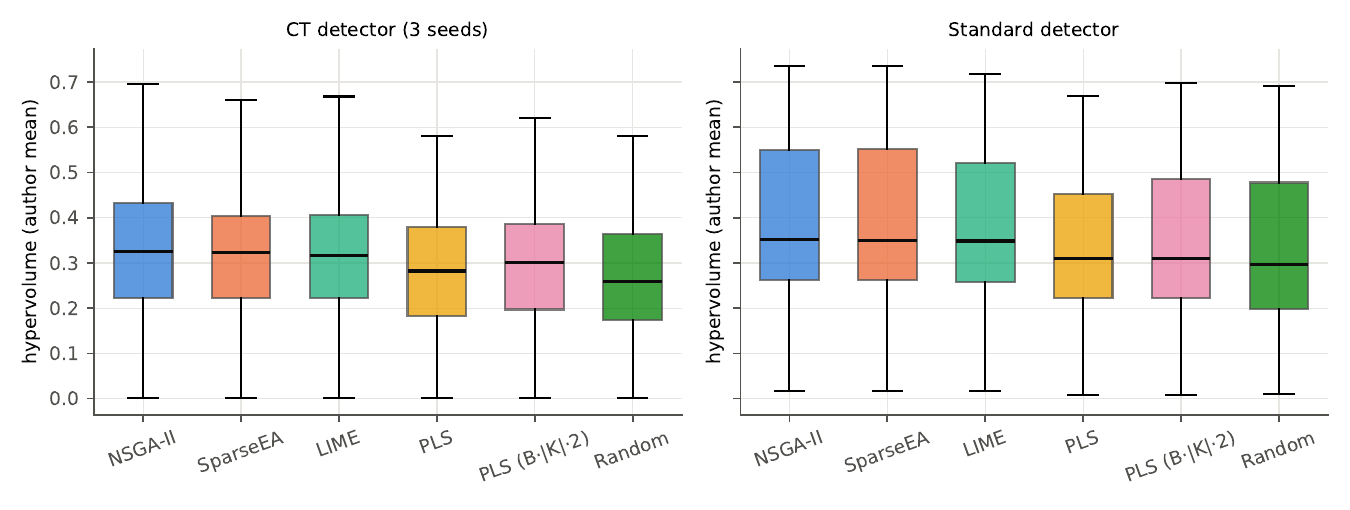}
\caption{Hypervolume by method (author means) for the CT detectors (left) and the standard detector (right).}\label{fig:hv}
\end{figure}

\begin{figure}[tbp]
\centering
\maybeincludegraphics[width=0.75\textwidth]{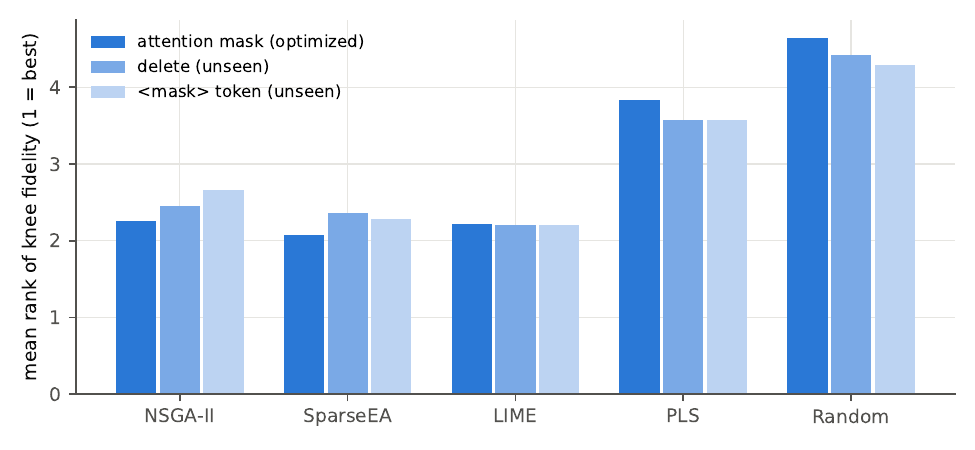}
\caption{Mean rank of knee fidelity under the optimized deletion operation and two unseen ones.}\label{fig:s3}
\end{figure}

\begin{figure}[tbp]
\centering
\maybeincludegraphics[width=0.75\textwidth]{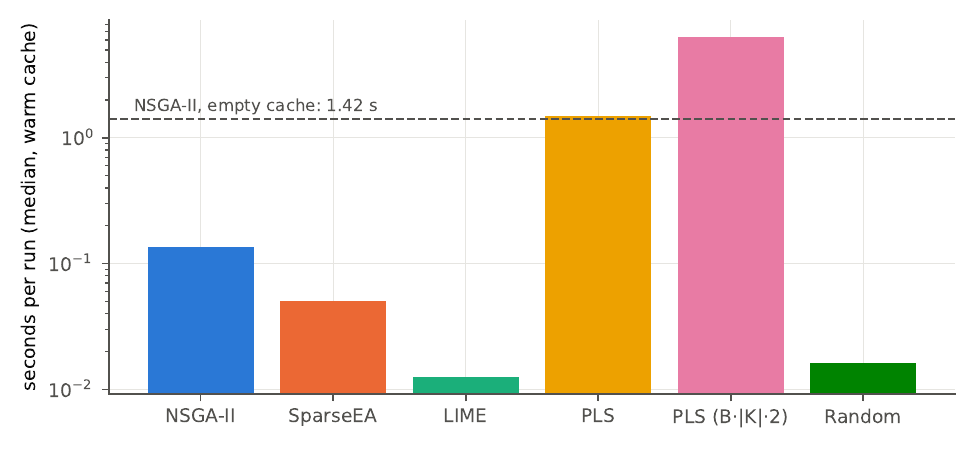}
\caption{Median seconds per run with a filled cache (log scale); the dashed line marks NSGA-II with an empty cache.}\label{fig:cost}
\end{figure}

\begin{figure}[tbp]
\centering
\maybeincludegraphics[width=0.75\textwidth]{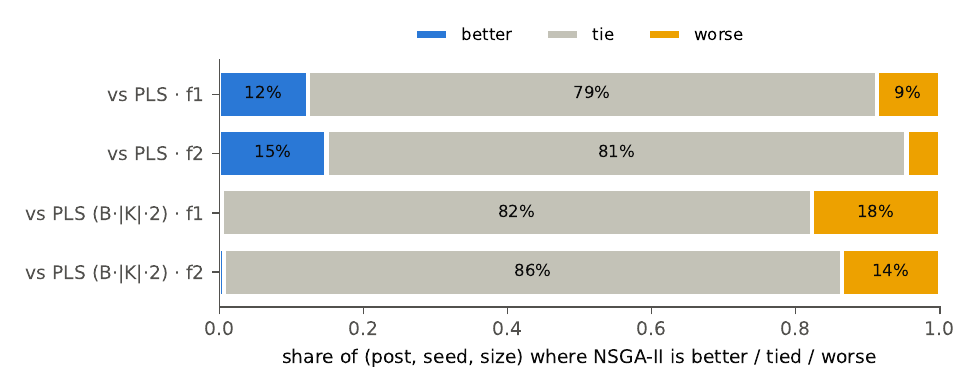}
\caption{Best $f_1$ and $f_2$ at the sizes optimized by PLS: share of (post, seed, size) cases where NSGA-II is better, tied or worse.}\label{fig:persize}
\end{figure}

Fig.~\ref{fig:hv} shows the distribution of hypervolume by method for both detectors. Fig.~\ref{fig:s3} shows the ranking of knee fidelity under the three deletion operations, Fig.~\ref{fig:cost} shows the time per run, and Fig.~\ref{fig:persize} compares NSGA-II with PLS at the sizes PLS optimizes.

\section{Deletion and insertion curves}
The area over the perturbation curve (AOPC) is a criterion that no method optimizes directly, although its deletion and insertion versions measure comprehensiveness and sufficiency in probability over all sizes. We ranked units by their frequency on the front of a single NSGA-II run (averaged over sizes; seed 0, the same budget as one LIME run), by their frequency on the union of the 30 NSGA-II fronts, by a ranking derived from one LIME run and at random. The LIME ranking orders units by how many of LIME's top-$k$ masks ($k=1,\dots,n$) contain them. As in the LIME package, these masks come from forward selection up to six units and from the largest absolute coefficients beyond that, so the ranking reflects LIME's own feature selection rather than the sign of its coefficients. For each ranking, we computed the AOPC when removing the top-$j$ units (deletion, higher is better) or keeping only them (insertion, lower is better), for $j=1,\dots,n-1$. Under the attention mask, the single-run ranking reached a deletion AOPC of 0.63, compared with 0.56 for LIME and 0.28 for random orders. Its insertion AOPC was $-0.020$, compared with 0.022 and 0.241 (keeping the top units slightly raised the probability of $\yhat$). Against LIME, the matched-pairs effect was $r=0.87$ for deletion and $r=0.99$ for insertion ($p_{\text{Holm}}<10^{-7}$). Deleting the text, which the optimizer never saw, gave the same pattern (0.66, 0.61 and 0.33 for deletion; $-0.015$, 0.023 and 0.269 for insertion; $r=0.75$ and $0.99$ against LIME, $p_{\text{Holm}}\leq2\times10^{-6}$). Pooling 30 runs changed the AOPC by less than 0.002, so a single run already yields a stable unit ranking that is better than LIME's at the same budget.

\section{ERASER metrics by method}
At the knee, NSGA-II and LIME did not differ significantly in ERASER sufficiency or comprehensiveness, SparseEA was slightly more sufficient than NSGA-II (by 0.005, $p=0.03$), and NSGA-II outperformed PLS in comprehensiveness by 0.017 ($p<10^{-3}$). Averaged over the PLS sizes, as in Hase et al., NSGA-II and PLS did not differ significantly in sufficiency and differed by less than 0.002 in comprehensiveness. PLS$^{\ast}$ was slightly better on both (differences below 0.004, $p<10^{-4}$), in line with the comparison per size. At the knee, the same pattern held under the unseen deletion operation.

\end{document}